\documentclass[conference]{IEEEtran}
\usepackage{times}
\usepackage[numbers,sort]{natbib}
\usepackage{multicol}
\usepackage{amsmath,amsfonts}
\usepackage{graphicx}
\makeatletter
\newcommand{\preservenativepdfgroup}{%
  \ifdefined\Gread@transgrouptrue
    \let\Gread@transgrouptrue\Gread@transgroupfalse
  \fi}
\makeatother
\usepackage{array,booktabs}
\usepackage{stfloats}
\usepackage[bookmarks=true]{hyperref}
\hypersetup{hidelinks,pdftitle={AssetWeave: Closing the Asset-to-Data Loop for Contact-Rich Robot Learning},
  pdfauthor={Zhifei Teng, Bo Feng, Zong Chen, Cheng Jiang, Yong Chen, Borui Zhang, Runchen Wei, Min Li, Zhouping Yin, Yiqun Li}}
\ifdefined\pdfsuppressptexinfo\pdfsuppressptexinfo=15\relax\fi
\begin{document}
\title{AssetWeave: Closing the Asset-to-Data Loop for Contact-Rich Robot Learning}
\author{%
  \IEEEauthorblockN{Zhifei Teng\textsuperscript{1}, Bo Feng\textsuperscript{1}, Zong Chen\textsuperscript{1}, Cheng Jiang\textsuperscript{2}, Yong Chen\textsuperscript{2},\\
    Borui Zhang\textsuperscript{1}, Runchen Wei\textsuperscript{1}, Min Li\textsuperscript{1}, Zhouping Yin\textsuperscript{1}, Yiqun Li\textsuperscript{1,*}}
  \IEEEauthorblockA{\textsuperscript{1}\,State Key Laboratory of Intelligent Manufacturing Equipment and Technology,\\
    Huazhong University of Science and Technology, Wuhan, China\\
    \textsuperscript{2}\,Geely, China\\
    \textsuperscript{*}\,Corresponding author: \href{mailto:liyiqun@hust.edu.cn}{liyiqun@hust.edu.cn}}}
\maketitle

\begin{abstract}
Simulation scales contact-rich manipulation data, yet prevailing workflows often fix assets and sensors upfront and feed rollouts one-way into training. Simplified assets may omit internal load paths, costly tactile models do not necessarily improve task-state recovery, and data collection may overlook evolving learning needs. We investigate how simulation can efficiently acquire task-relevant physical information and present AssetWeave, an asset-to-data framework that treats simulated assets as configurable physical experiments. AssetWeave constructs parameterized assets to elicit informative mechanical responses, decouples contact physics from sensory readout to characterize information recoverability, and couples a privileged world model with a target learner to adapt subsequent experiments. Experiments show that coupled load paths expose mechanical responses absent from simplified assets, tactile recoverability depends on the target physical variable rather than modeling complexity or resolution alone, and WeaveLab's feedback-guided acquisition improves downstream dynamics prediction and policy generalization under matched interaction budgets, pointing from static data generation toward an adaptive virtual laboratory.
\end{abstract}

\IEEEpeerreviewmaketitle

\section{Introduction}

\begin{figure*}[!t]
  \centering
  \begingroup
    \preservenativepdfgroup
    \includegraphics[width=\linewidth]{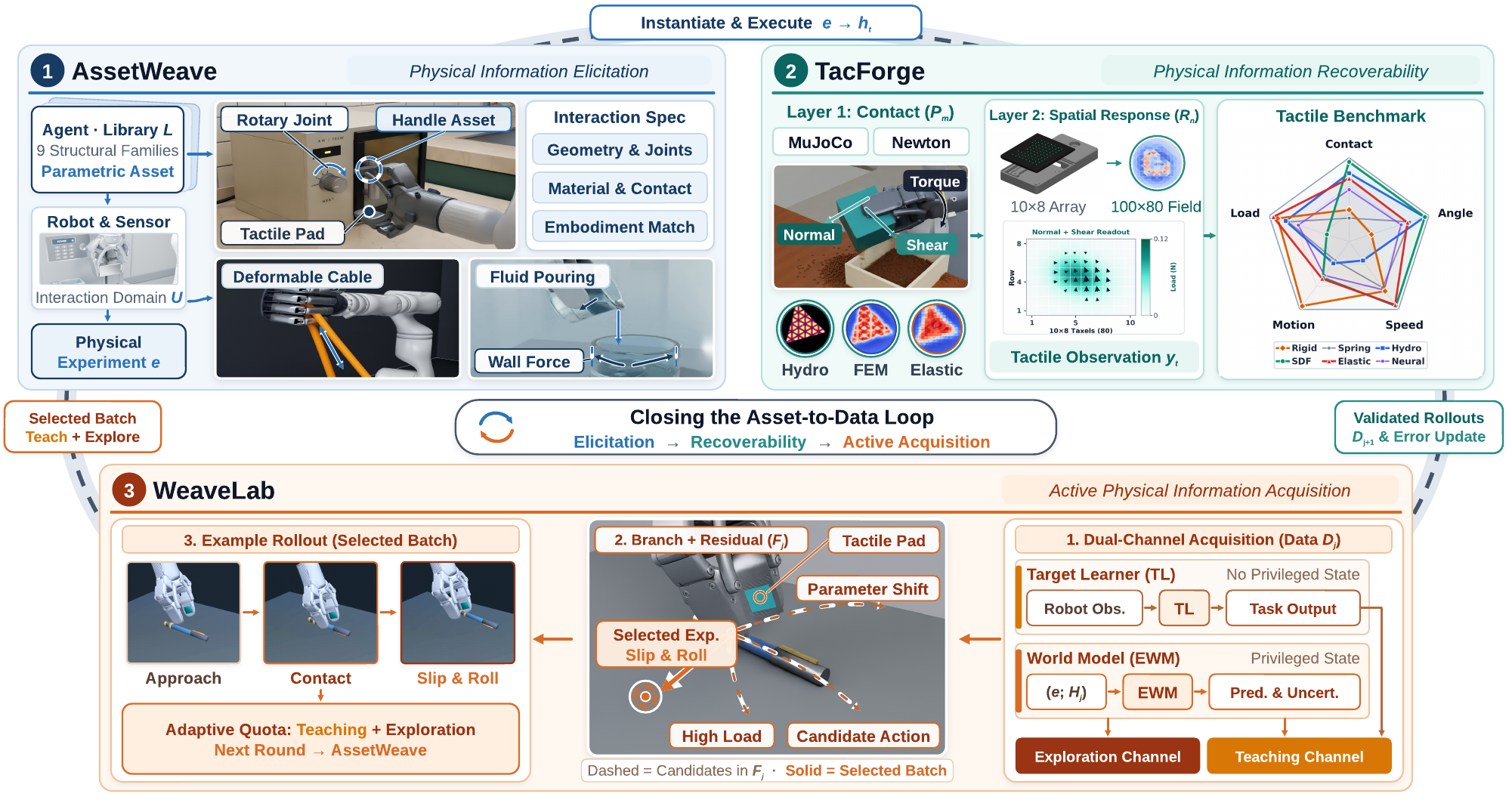}%
  \endgroup
  \caption{The asset-to-data loop for contact-rich robot learning. AssetWeave configures physical interactions, TacForge maps contact responses to tactile observations, and WeaveLab couples world-model predictions with learner feedback to select experiments whose trajectories augment the training set.}
  \label{fig:asset-to-data-loop}
\end{figure*}

In contact-rich manipulation such as opening a spring-loaded latch or stretching a cable, mechanical responses are governed jointly by geometry, structural constraints, material properties, and contact conditions. Physical simulation enables repeatable, large-scale collection of interaction data across diverse objects and scenes. When training objects and environments are held fixed, additional demonstrations can yield diminishing gains in policy generalization~\citep{lin2025data}. A central question for contact-rich robot learning is therefore which physical properties and interaction conditions to vary during data collection, and when.

Large-scale manipulation benchmarks primarily expand object, scene, and task diversity around task success~\citep{robocasa365,molmoSpaces}, whereas physically grounded assets and tactile simulation resolve the contact mechanics underlying those outcomes~\citep{artvip,tacsl}: two commands may both open a latch, yet one more clearly exposes the torque required to retract its bolt. Because active interaction elicits signals unavailable to passive observation~\citep{bohg2017interactive} and sensory channels bound what can be recovered~\citep{cover2006elements}, we treat simulated assets as configurable physical experiments. Feeding the learner's evolving needs back into asset configuration and interaction design closes the asset-to-data loop.

To realize this loop, we present AssetWeave (Fig.~\ref{fig:asset-to-data-loop}), a unified framework for contact-rich robot learning. Its asset and environment module provides a parametric construction library for agents to synthesize mechanically grounded assets and interactive scenes with controllable physical variables; TacForge establishes multi-fidelity force--tactile simulation and a unified benchmark to characterize task-information recoverability; and WeaveLab couples privileged world-model forecasts with an independent target learner to guide subsequent asset configurations and actions. Together, these components turn simulation from a static data source into an adaptive virtual laboratory.

\section{Related Work}

\subsection{Asset and Environment Construction}

From MuJoCo~\citep{mujoco} and Isaac Sim~\citep{isaacsim} to Newton~\citep{newton}, physics engines and simulation platforms provide the foundation for robot interaction modeling. Building on this infrastructure, RoboCasa365~\citep{robocasa365} and MolmoSpaces~\citep{molmoSpaces} establish large-scale open asset libraries and task ecosystems. Beyond scale, ArtVIP~\citep{artvip} enhances articulated assets through tuned dynamics and modular interactions, while ContactBench~\citep{contactbench} introduces tunable mechanical resistance and tactile simulation. To automate construction, Articulate-Anything~\citep{articulateAnything} synthesizes articulated assets via agentic code generation and iterative verification, while SceneSmith~\citep{scenesmith} extends this automation to interactive indoor scenes through hierarchical multi-agent collaboration and physics-based verification.

\subsection{Tactile Simulation and Evaluation}

Tactile simulation encompasses contact dynamics, spatial deformation, and sensory signal generation. For vision-based tactile sensors, DiffTactile~\citep{difftactile} predicts marker motion through finite-element deformation. For electrical array sensing, OpenTac~\citep{opentac} combines elastic contact modeling with array readout, while CableVLA~\citep{cablevla} employs multiple contact spheres per taxel and simulation-privileged supervision to learn resistive tactile representations for manipulation. Underlying contact models range from analytical force fields~\citep{tacsl} and hydroelastic contact~\citep{hydroshear} to continuum mechanics~\citep{taccel}, offering different fidelity--efficiency trade-offs. For evaluation, Sparsh~\citep{higuera2025sparsh} introduces TacBench to assess vision-based tactile representations through tasks such as force estimation and slip detection, while ViTacLab~\citep{vitaclab} evaluates contact-force accuracy, wrench consistency, and manipulation performance.

\subsection{Robot Data Synthesis and Adaptive Collection}

MimicGen~\citep{mimicgen} transforms demonstration segments to match new object poses and executes them in simulation to scale training data. For contact-rich manipulation, Yang et al.~\citep{YangL-RSS-25} combine kinematic retargeting with trajectory optimization to generate dynamically feasible motions across robot embodiments and physical parameter settings. For data curation, DemInf~\citep{HejnaJ-RSS-25} evaluates and filters demonstrations by estimating each trajectory's average contribution to state--action mutual information across the dataset. Active exploration determines what to collect next: Plan2Explore~\citep{plan2explore} uses a world model to select actions expected to yield novel observations. Policy-specific acquisition further considers the value of data to the learner: RoboART~\citep{roboart} targets conditions where a policy is likely to fail, while GUILD~\citep{guild} uses data attribution to select subsequent collection tasks. Extending this loop to recursive self-improvement (RSI), EmbodiRSI~\citep{embodirsi} leverages execution feedback for simulation-assisted iterative policy improvement.

\section{Research Question and Hypotheses}

Why does scaling simulated rollouts on fixed setups yield diminishing returns for contact-rich manipulation? We posit that simulation's learning utility is governed by a three-stage information chain---mechanical elicitation, sensory readout, and competence-aligned selection---and saturates whenever any stage bottlenecks task-relevant information, regardless of rollout volume or solver cost.

Along the loop in Fig.~\ref{fig:asset-to-data-loop}, we test three hypotheses. \textbf{(H1) Information Elicitation:} kinematic simplifications alias distinct contact loads under nearly identical poses, whereas coupled internal load paths elicit mechanical transitions and load signatures that disambiguate latent states. \textbf{(H2) Information Recoverability:} contact--readout pipelines impose variable-specific bottlenecks, so higher modeling complexity or spatial resolution does not uniformly improve recovery across geometric, force, and dynamic contact states. \textbf{(H3) Active Information Acquisition:} because unguided sampling can revisit well-covered conditions, adapting asset parameters and actions to model feedback improves learning efficiency over feedback-free sampling under matched interaction budgets.

\begin{figure*}[!t]
  \centering
  \begingroup
    \preservenativepdfgroup
    \includegraphics[width=\linewidth]{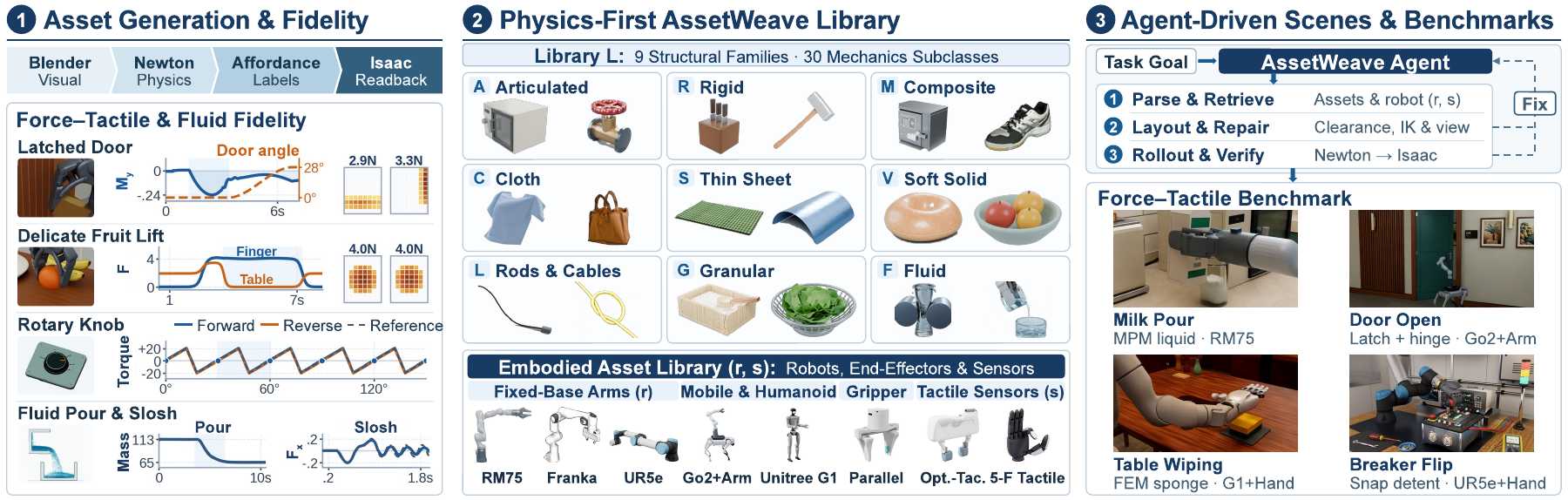}%
  \endgroup
  \caption{Asset and environment construction in AssetWeave. The left panel shows the four-stage construction process and examples of force, tactile, and fluid responses. The center panel shows nine structural families alongside robots, end effectors, and sensors. The right panel shows agent-driven scene organization and a high-fidelity force--tactile manipulation benchmark built with these assets.}
  \label{fig:asset-environments}
\end{figure*}

\section{Method}

\subsection{AssetWeave}

AssetWeave organizes physical construction knowledge into a library of reusable parametric methods $\mathcal{L}$ spanning nine structural families and thirty mechanical subclasses (Fig.~\ref{fig:asset-environments}). Agents retrieve, compose, and extend these methods to jointly instantiate visual and load-bearing geometries, constitutive and contact models, and mechanical constraints, verifying force--tactile responses via loading tests. Physical structures are translated into interaction annotations across four dimensions---force transmission and mechanism coupling, embodiment compatibility, state transitions, and force--tactile observability---binding manipulation regions, primitives, and parameter ranges to underlying geometries, joints, and material elements so descriptions co-adapt with mechanism motion, deformation, and parameter shifts.

For each task, agents assemble a scene for a parameterized asset $a_\theta$, robot $r$, and sensor configuration $s$. They iteratively refine the scene configuration $c$ by checking reachability, collisions, and mechanism motion. Matching asset-level interaction annotations to scene constraints and robot capabilities defines the candidate interaction domain $\mathcal{U}(a_\theta,c,r,s)$. Each command $u$ pairs a discrete manipulation primitive with continuous action parameters. Asset construction and scene composition thus define a structured space of parameterized physical experiments $e=(a_\theta,c,r,s,u)$, with controllable physical properties, feasible interactions, and sensor configurations as explicit design variables for adaptive data acquisition.

\subsection{TacForge}

TacForge decomposes force--tactile simulation into contact physics and spatial readout. Contact model $\mathcal{P}_m$ computes mechanical responses $h_t$ via rigid, compliant, hydroelastic, or continuum mechanics, while readout model $\mathcal{R}_n$ maps response histories $h_{\leq t}$ to tactile observations $y_t$ under sensor configuration $s$ via signed distance fields (SDFs), elastic kernels, numerical integration, or neural-physics approximations:
\begin{equation}
\label{eq:tacforge-readout}
h_t=\mathcal{P}_m(x_t,u_t;\theta),\qquad
y_t=\mathcal{R}_n(h_{\leq t};s),
\end{equation}
where $x_t$, $u_t$, and $\theta$ denote the physical state, command, and asset parameters, respectively. Compatible $(\mathcal{P}_m,\mathcal{R}_n)$ pairs form multi-fidelity pipelines spanning continuous fields and discrete taxel arrays, recording wrist wrenches and taxel loads or displacements under unified conventions.

For a fixed pipeline and sensor configuration, let $Z$, $H$, and $Y$ denote a task-relevant physical variable, response history, and observation; when $Z\to H\to Y$ forms a Markov chain, the data processing inequality~\citep{cover2006elements} gives $I(Z;Y)\leq I(Z;H)$. Since high-dimensional mutual information is difficult to estimate directly, TacForge uses held-out decoding of physical states and contact events to probe the recoverability of manipulation-relevant information for tactile representation learning, while measuring computational cost by runtime.

\subsection{WeaveLab}
\label{subsec:weavelab}

\begin{figure}[!t]
  \centering
  \begingroup
    \preservenativepdfgroup
    \includegraphics[width=\columnwidth]{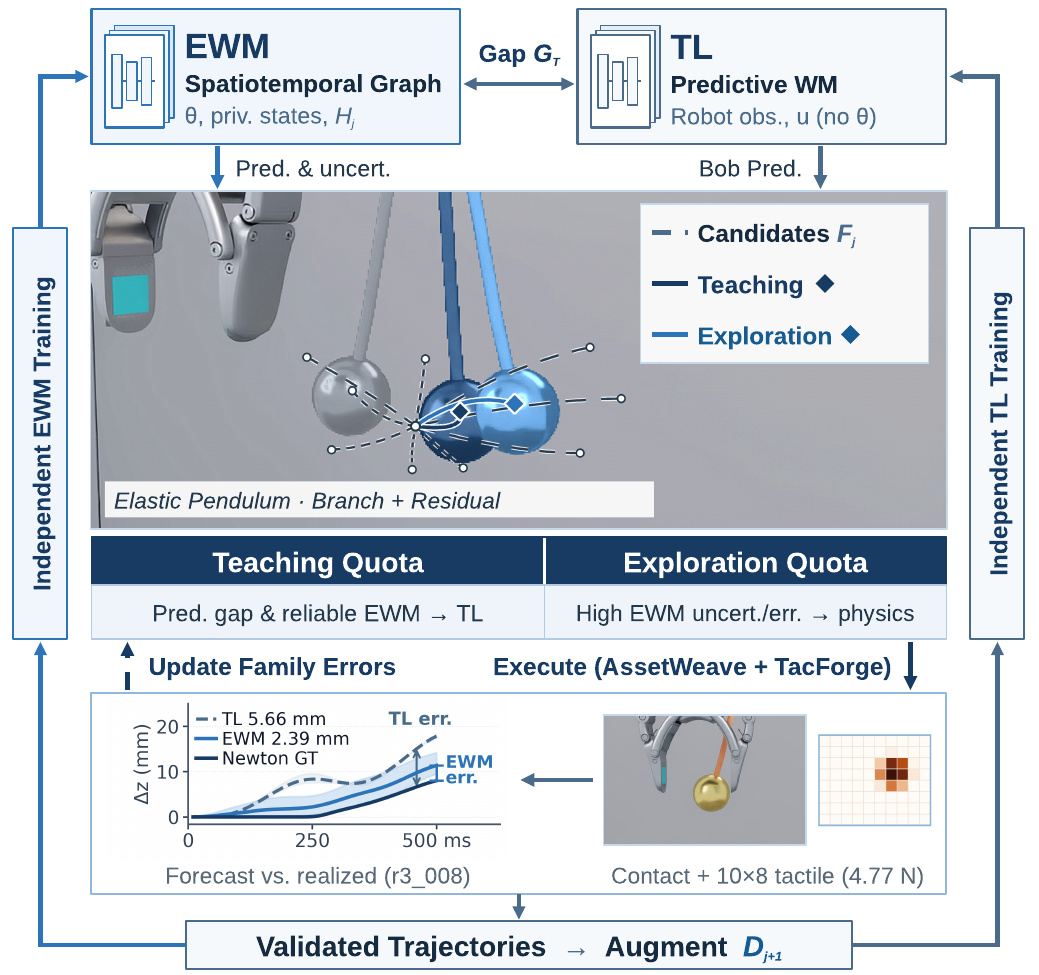}%
  \endgroup
  \caption{WeaveLab on an elastic-tether pendulum. Privileged EWM and observation-limited TL score candidate actions ($\mathcal{F}_j$) before execution, splitting the quota between teaching (dark blue, reliable EWM targeting TL gaps) and exploration (light blue, unresolved physics). Realized trajectories and $10\times8$ tactile readouts refresh family errors $(E_f, T_f)$ and augment $\mathcal{D}_{j+1}$ to update both models independently.}
  \label{fig:weavelab}
\end{figure}

WeaveLab formulates adaptive data acquisition as dual-model physical experiment design (Fig.~\ref{fig:weavelab}). Given setup $(c, r, s)$, candidates are parameterized as $e = (b, \alpha, \delta u) \in \mathcal{F}_j$: branch $b$ specifies asset parameters $\theta$, primitive, and contact region; $\alpha$ and $\delta u$ denote continuous parameters and bounded trajectory residuals; and interaction family $f(b)$ pools historical errors across related branches. A privileged Environment World Model (EWM; using $\theta$, privileged states, and history $\mathcal{H}_j$) forecasts physical responses alongside an observation-limited Target Learner (TL).

Under an equal per-branch budget, each candidate is scored before execution on two non-exclusive channels (with $[x]_+ = \max(0, x)$):
\begin{equation}
\label{eq:weavelab-scores}
\begin{aligned}
S_{\mathrm{teach}}(e) &= g_E(e)\,[G_T(e) - m_E(e)]_+,\\
S_{\mathrm{explore}}(e) &= [\sigma_E(e)-\tilde{\sigma}_E]_+ + [E_f-\tau_E]_+ + [E_f-T_f]_+,
\end{aligned}
\end{equation}
where $E_f, T_f$ are historical errors of EWM and TL on $f(b)$, and $\sigma_E(e)$ is EWM's ensemble disagreement (median $\tilde{\sigma}_E$, tolerance $\tau_E$). Gate $g_E(e) = \mathbb{I}[E_f < T_f \land \sigma_E(e) \le Q_{0.75}(\sigma_E)]$ permits teaching only when EWM is more accurate and confident, crediting capability gaps $G_T(e)$ exceeding margin $m_E(e)$ (from $E_f$ and $\sigma_E(e)$)---multi-step forecast discrepancy for predictive TLs, or expected task loss and contact violations for policy TLs.

Summing each branch's top-two scores per channel splits the round-$j$ quota before selecting top candidates and their local residual variants. Executing them via AssetWeave and TacForge augments $\mathcal{D}_{j+1}$ to train both models independently and refresh $(E_f, T_f)$ against saved forecasts. On the elastic-tether pendulum (Fig.~\ref{fig:weavelab}), $G_T(e)$ is estimated before execution as the mean 3D distance between 50-step EWM and TL bob-position forecasts for the same candidate poke.

\section{Experiments}

\subsection{Asset and Environment Construction}
\label{subsec:exp-asset-construction}

\begin{figure*}[!t]
  \centering
  \includegraphics[width=\linewidth]{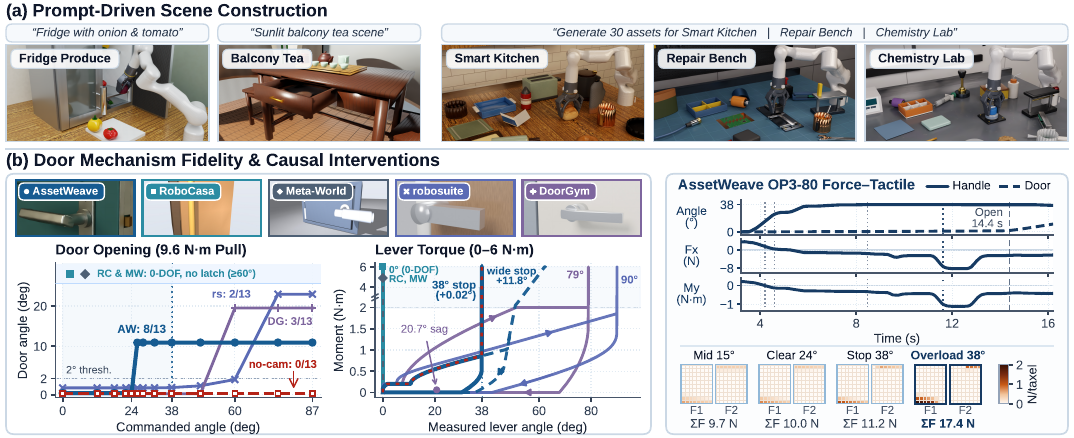}
  \caption{(a) Five scenes built by Gemini 4 Neon with AssetWeave from three prompts. (b) AssetWeave (AW) versus four door baselines (RC, MW, rs, DG) and same-lock ablations. \textbf{Left:} $9.6\,\mathrm{N\cdot m}$ pull opening over 13 commanded angles (no-cam, red dashed, disconnects the cam; RC/MW are fixed 0-DOF latchless handles, $\ge 60^\circ$ in sustained pull). \textbf{Center:} $0\text{--}6\,\mathrm{N\cdot m}$ lever hysteresis loops (arrows: loading/unloading; red dots: no-cam; blue dashed: wide stop, widened handle stop). \textbf{Right:} OP3-80 angles, wrist $F_x$/$M_y$, and bilateral $10\times8$ tactile arrays ($\Sigma F = F_1 + F_2$).}
  \label{fig:exp-a}
\end{figure*}

Using AssetWeave with Gemini 4 Neon and Isaac Sim's Newton backend~\citep{isaacsim,newton}, we synthesize interactive scenes from concise prompts (Fig.~\ref{fig:exp-a}(a)). On the refrigerator scene, six models across the Gemini, GPT, and DeepSeek families receive identical task prompts and a 30-minute completion budget, with either AssetWeave's documented interfaces or direct use of Isaac Sim. All six complete asset synthesis, scene assembly, and task execution with AssetWeave, compared with two without it, where failures primarily arise from simulator API usage. Generated scenes are further examined through standardized robot interactions and force--tactile feedback.

\begin{table}[!b]
  \centering
  \caption{Task-Relevant Informativeness and Computational Efficiency}
  \label{tab:tactile-benchmark}
  \footnotesize
  \setlength{\tabcolsep}{0.45pt}
\begin{tabular*}{\columnwidth}{@{\extracolsep{\fill}}l*{9}{c}@{}}
\toprule
Method & Pos. & Contact & Shape & Count & Angle & $F_z$ (N) & Motion & Slip & Time \\
 & (mm)$\downarrow$ & F1$\uparrow$ & Acc.$\uparrow$ & Acc.$\uparrow$ & ($^{\circ}$)$\downarrow$ & MAE$\downarrow$ & F1$\uparrow$ & F1$\uparrow$ & (s)$\downarrow$ \\
\midrule
Rigid Box & 6.39 & 0.824 & 0.606 & 0.735 & 45.9 & 1.13 & \textbf{0.796} & \textbf{0.736} & 34.61 \\
Spring-Sphere & 6.68 & 0.810 & 0.685 & 0.695 & 37.1 & 1.49 & 0.613 & 0.673 & 44.99 \\
Hydroelastic & 6.76 & 0.886 & \textbf{0.736} & 0.733 & 33.7 & 1.40 & 0.624 & 0.609 & 355.64 \\
SDF Response & 6.42 & \textbf{0.905} & 0.709 & 0.714 & \textbf{33.6} & 2.79 & 0.682 & 0.626 & \textbf{11.05} \\
Elastic Kernel & \textbf{6.27} & 0.877 & 0.709 & \textbf{0.764} & 37.6 & \textbf{0.98} & 0.686 & 0.576 & 12.02 \\
Neural Physics & 6.77 & 0.858 & 0.677 & 0.706 & 39.1 & 1.83 & 0.673 & 0.601 & 37.41 \\
\midrule
\multicolumn{10}{@{}l}{\textbf{Dense}} \\
Hydroelastic & 3.58 & 0.926 & 0.911 & 0.963 & 12.1 & 1.31 & 0.625 & 0.697 & \textemdash{} \\
SDF Response & 3.28 & 0.969 & 0.887 & 0.924 & 11.7 & 1.82 & 0.620 & 0.662 & \textemdash{} \\
Elastic Kernel & 4.06 & 0.942 & 0.892 & 0.905 & 12.5 & 0.87 & 0.589 & 0.658 & \textemdash{} \\
\bottomrule
\end{tabular*}

\end{table}

Across 13 commanded handle angles under a $9.6\,\mathrm{N\cdot m}$ pull (Fig.~\ref{fig:exp-a}(b)), RoboCasa~\citep{Nasiriany-RSS-24} and Meta-World~\citep{pmlr-v100-yu20a} opened by direct pulling, whereas AssetWeave, robosuite~\citep{robosuite}, and DoorGym~\citep{doorgym} required handle rotation (opening in 8/13, 2/13, and 3/13 settings, respectively). In a separate sustained pull at the same torque cap, AssetWeave and DoorGym settled at $60.1^\circ$ and $57.8^\circ$, respectively. With the AssetWeave cam disconnected, the bolt stayed extended at the $38^\circ$ stop. Widening the stop preserved the same eight opening settings but increased overload travel. At the original stop, total fingertip normal force rose from $11.2$ to $17.4\,\mathrm{N}$ with negligible handle motion. In the compliant-cam model, increasing latch spring preload and stiffness delayed release by $2.2^\circ$. The lock thus offers tunable release conditions and tactile readouts that distinguish loads at nearly identical handle angles (H1).

\subsection{Task-Oriented Tactile Simulation Benchmark}

\begin{figure}[!t]
  \centering
  \begingroup
    \preservenativepdfgroup
    \includegraphics[width=\columnwidth]{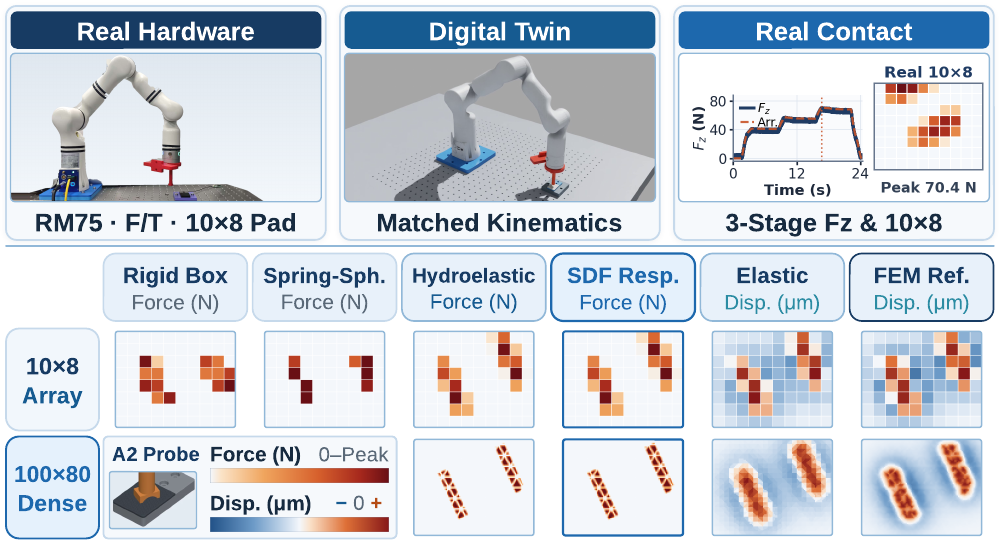}%
  \endgroup
  \caption{Hardware testbed, digital twin, and three-stage loading trace (top). Six models yield $10\times8$ arrays for the dual-ridge probe (bottom). Four, including the FEM reference, also yield $100\times80$ force or displacement fields.}
  \label{fig:tacforge-benchmark}
\end{figure}

Using a $10\times8$ resistive tactile array and 28 probe models, we construct 600 interaction conditions across six tasks spanning contact geometry, wrist loading, motion state, and prescribed interfacial slip (Fig.~\ref{fig:tacforge-benchmark}). Beyond discrete 80-taxel arrays, the hydroelastic, SDF, and elastic-kernel pipelines also generate $100\times80$ dense force or displacement fields to examine how spatial discretization affects tactile information retention, while Neural Physics trains a student on finite-element references to predict taxel loads from rigid-contact states and SDF features. Array pipelines are jointly evaluated across a mixed test set of 230 simulated and 30 real-world trials.
\looseness=-1

\begin{table}[!b]
  \centering
  \caption{Equal-Budget Evaluation on Vault Door Opening}
  \label{tab:vault-door}
  \footnotesize
  {\setlength{\tabcolsep}{1.5pt}
\begin{tabular*}{\columnwidth}{@{\extracolsep{\fill}}l*{5}{c}@{}}
\toprule
Method & Valid & IL Succ. & Viol. / $F_{\mathrm{pk}}$ & WM CF & Slip \\
 & demos & $\uparrow$ & $\downarrow$ / N & $\lVert\Delta\mathrm{Door}\rVert$ ($^{\circ}$)$\downarrow$ & F1$\uparrow$ \\
\midrule
\multicolumn{6}{@{}l}{\textbf{50-Trial Budget} (20 test scenarios)} \\
Random & 40 & 8/20 (40\%) & \textbf{0} / 4.8 & 23.44 & 0.00 \\
Clean IL & 50 & 1/20 (5\%) & 14 / 4.5 & 18.82 & 0.00 \\
No-FB & 41 & 2/20 (10\%) & \textbf{0} / 4.8 & 19.10 & \textbf{1.00} \\
\textbf{WeaveLab} & 36 & \textbf{13/20 (65\%)} & \textbf{0} / 4.9 & \textbf{10.10} & \textbf{1.00} \\
\midrule
\multicolumn{6}{@{}l}{\textbf{100-Trial Budget} (50 test scenarios)} \\
Random & 79 & 24/50 (48\%) & 1 / 7.05 & 22.29 & 1.00 \\
\textbf{WeaveLab} & 77 & \textbf{31/50 (62\%)} & \textbf{0} / 7.11 & \textbf{8.93} & 1.00 \\
\bottomrule
\end{tabular*}}

\end{table}

Table~\ref{tab:tactile-benchmark} reveals task-dependent trade-offs between runtime and information recoverability. Rigid contact efficiently resolves motion and prescribed slip, whereas deformable contact incurs higher cost while improving shape recovery. Dense field readouts further improve geometric recovery, but their benefits do not consistently extend to motion recognition. SDF and elastic-kernel readouts run fastest because they do not participate in dynamics integration. Relative to its SDF baseline, Neural Physics reduces wrist-force error while slightly degrading other metrics. These results support H2: information recoverability depends on matching contact physics and sensory readout to the physical states and contact events required by the downstream learner, rather than increasing modeling complexity or spatial resolution alone. All asset demonstrations and subsequent experiments use the SDF tactile readout for its fast non-intrusive runtime and high contact F1.

\subsection{Learning from Generated Interaction Data}

On the vault door-opening task, WeaveLab guides data acquisition across contact-critical regimes for a target learner (TL) pairing a downstream world model (WM) and diffusion policy. We compare against Random (uniform sampling), Clean IL (nominal successes only, omitting fault regimes), and No-FB (feedback-free sampling across nominal, fault, and slip regimes). Under a 50-trial budget (Table~\ref{tab:vault-door}, reporting policy success and torque violations/peak wrist force Viol./$F_{\mathrm{pk}}$ alongside WM counterfactual door-angle error WM~CF and slip classification Slip~F1), WeaveLab achieves the highest success across IID and OOD lock settings ($13/20$; $6/8$ OOD vs.\ $\le 4/8$ for baselines) and lowest WM~CF error. Scaling to 100 trials, WeaveLab still outperforms Random despite fewer valid demonstrations, concentrating gains in critical slip-recovery regimes ($6/14$ unlocked vs.\ $0/14$ for Random).

On the elastic-tether pendulum with configurable tether stiffness, WeaveLab collects data for dynamics prediction, where discrepancies between privileged EWM and observation-limited TL bob-trajectory forecasts estimate teaching demand. Starting from 15 shared trajectories, WeaveLab, parameter-coverage, and random sampling each collect 10, 10, and 15 trials in Rounds 1--3. WeaveLab adapts its teaching-to-exploration split (2:8, 1:9, 2:13) and shifts exploration from lateral bob pokes to mid-tether interactions as EWM's lateral-poke error drops from 2.717 to $0.983\,\mathrm{mm}$. It attains the lowest Round-1 TL error ($1.386\,\mathrm{mm}$ vs.\ $>1.6\,\mathrm{mm}$ for baselines) and reaches $0.977\,\mathrm{mm}$ by Round~3, versus $0.989$ and $0.992\,\mathrm{mm}$ for random and parameter-coverage sampling. In this simpler task, targeted early-stage exploration proves most critical, whereas all three methods perform similarly in later rounds. Together, both experiments support H3: adapting physical experiments to feedback improves downstream learning efficiency over feedback-free sampling under matched interaction budgets.

\section{Conclusion}

AssetWeave connects parametric asset construction, multi-fidelity force--tactile simulation, and learner-guided data acquisition through configurable physical experiments. In the coupled door mechanism, fingertip normal force continued to rise after the handle hit its stop, exposing overload states that handle angle alone could not resolve (H1). In the tactile benchmark, dense readouts improved contact localization and geometric recovery, whereas rigid contact gave the strongest array-based motion and slip recognition (H2). Under matched interaction budgets, WeaveLab used feedback to target informative regimes, improving downstream dynamics prediction and policy generalization over feedback-free sampling (H3).

Currently, closed-loop validation across the three modules remains limited; WeaveLab uses simplified scenarios with task-specific imitation policies and world models, and hardware validation focuses on tactile benchmarking. Our next focus is more thorough end-to-end validation of the full loop across tunable assets and multi-fidelity force--tactile simulation, together with a generalizable EWM and generalist vision-language-action (VLA) and world-action model (WAM) learners. We envision WeaveLab as an adaptive virtual laboratory for simulation-grounded RSI, where verifiable contact feedback continuously guides subsequent physical experiments.

\bibliographystyle{plainnat}
\bibliography{references_print}
\end{document}